%% file: main.tex
\documentclass[10pt,a4paper,twocolumn]{deepmind}

\usepackage{booktabs}
\usepackage{amsmath,amssymb,amsfonts}
\usepackage{amsthm}
\usepackage[title]{appendix}
\usepackage{graphicx}
\usepackage{manyfoot}
\usepackage{multirow}
\usepackage{tabularx}
\usepackage{xcolor}
\usepackage{xr}
\usepackage{subcaption}

\usepackage{array}
\usepackage{tabularx}
\usepackage{multirow}
\usepackage{makecell}
\usepackage[table]{xcolor}

\definecolor{naturebody}{HTML}{FBF1E4}
\definecolor{naturehead}{HTML}{F2DFC1}
\definecolor{naturesubhead}{HTML}{F7E9D4}
\definecolor{naturebest}{HTML}{EFD5AC}

\makeatletter
\newcommand*{\addFileDependency}[1]{
  \typeout{(#1)}
  \@addtofilelist{#1}
  \IfFileExists{#1}{}{\typeout{No file #1.}}
}\makeatother

\newcommand*{\addExternalDocument}[1]{%
  \externaldocument{#1}%
  \addFileDependency{#1.tex}%
  \addFileDependency{#1.aux}%
}
\addExternalDocument{supp}

\begin{document}

\title{%
Spike-guided Distillation Enables Energy-Efficient Multimodal Reasoning
}


\author[1]{\fnm{Zinan} \sur{Liu}}
\author[1]{\fnm{Soumyaratna} \sur{Debnath}}
\author[1]{\fnm{Zhaolin} \sur{Men}}
\author*[1]{\fnm{Lin} \sur{Wang}}
\email{linwang@ntu.edu.sg}

\affil[1]{\orgdiv{School of Electrical and Electronic Engineering}, \orgname{Nanyang Technological University}, \orgaddress{\postcode{639798}, \country{Singapore}}}

\input{sections/abstract}

\maketitle

\input{sec/1_intro_v3}
\input{sec/4_experiments_v2}

\input{sec/new_discussion}
\input{sec/3_method_v2}

\bibliography{references}

\end{document}

%% file: sections/abstract.tex

\abstract{%
Artificial intelligence has achieved remarkable progress in multimodal understanding through large Vision-Language Models (VLMs), which map visual and linguistic concepts into shared, continuous semantic spaces. However, the immense computational cost of the dense, synchronous matrix multiplications underlying these models fundamentally restricts their deployment in real-time, resource-constrained environments. By contrast, biological nervous systems process complex sensory streams with exceptional energy efficiency using sparse, event-driven temporal spikes. While Spiking Neural Networks (SNNs) replicate this biological efficiency, bridging the representational gap between the continuous, high-dimensional embeddings of modern VLMs and the discrete temporal dynamics of SNNs remains a formidable scientific challenge. Here, we introduce SpikeVLM, an end-to-end spike-guided knowledge distillation framework that translates continuous multimodal representations into a compact, event-driven spiking architecture. By stabilizing temporal spiking dynamics across hierarchical layers and explicitly aligning temporally aggregated spike tokens with the visual and linguistic manifolds of a teacher model, our framework enables SNNs to achieve complex, cross-modal reasoning. Evaluated across diverse static and neuromorphic benchmarks, SpikeVLM retains up to 92.5\% of the continuous model's reasoning performance while operating entirely on sparse synaptic events. This structural shift requires only 4.6\% of the original model parameters and reduces energy consumption by 84.3\%, providing a scalable pathway for integrating highly capable, energy-efficient neuromorphic perception into embodied AI and edge robotics.
}

\keywords{Vision-Language Models, Spiking Neural Networks, Knowledge Distillation, Neuromorphic Computing}


%% file: sec/1_intro_v3.tex

\begin{figure*}[t!]
    \centering
    \includegraphics[width=0.95\linewidth]{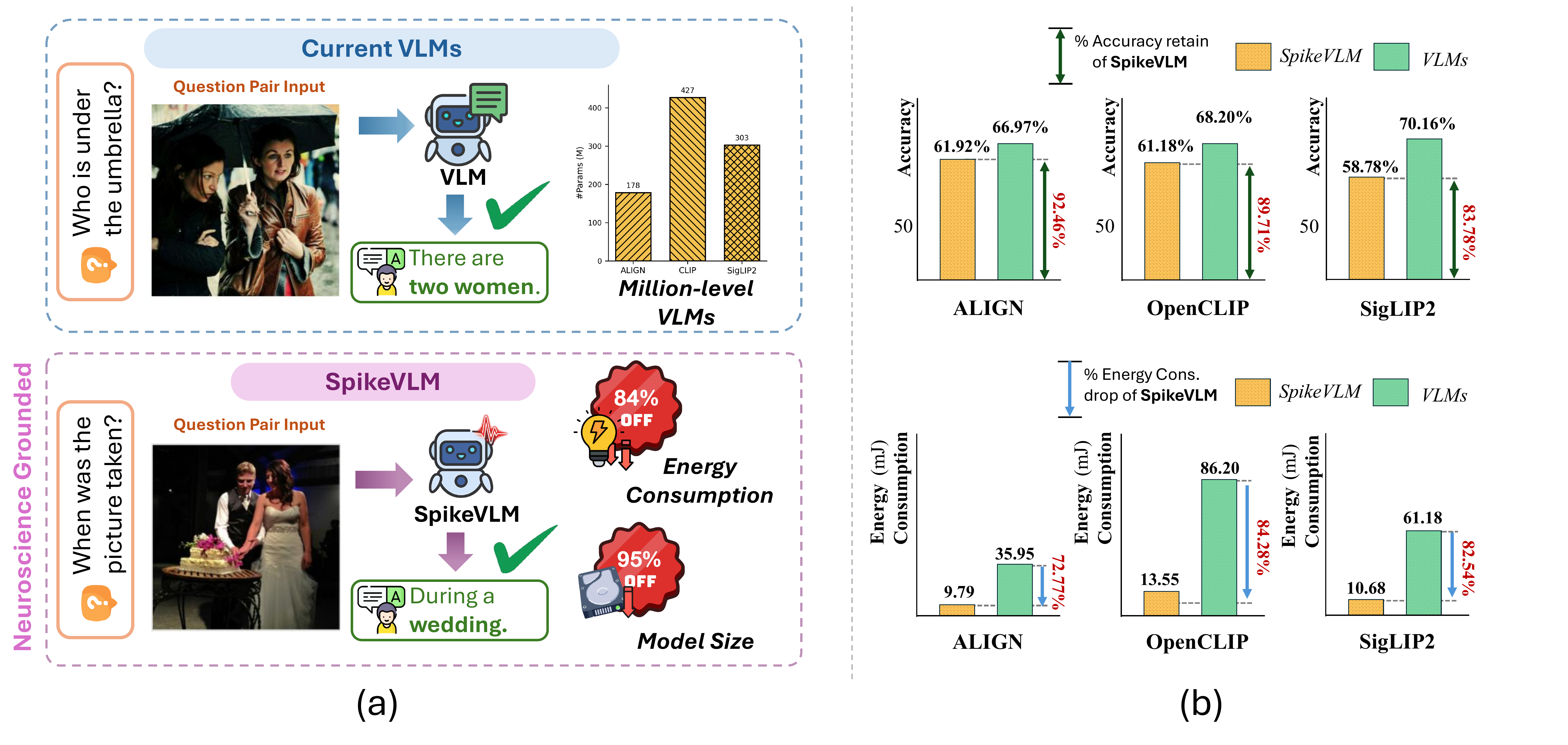}
    \caption{\textbf{(a)} Compared with SoTA million-level VLMs \cite{jia2021scaling, cherti2023reproducible, tschannen2025siglip}, our SpikeVLM enables neuromorphic VQA while substantially reducing energy consumption by 84.28\% and model size by 95.43\%. \textbf{ (b)} Our SpikeVLM achieves competitive accuracy while achieving low energy consumption compared to large backbone VLMs, such as ALIGN, OpenCLIP, SigLIP2 on VQA-v2. \textit{Zoom in for a better view.}}
    \label{fig:teaser_spikformer}
    \vspace{-10pt}
\end{figure*}

\noindent Large Vision-Language Models (VLMs) have become the dominant paradigm for general-purpose multimodal understanding~\cite{radford2021learning, jia2021scaling, li2022blip}, operating by embedding images and text within a shared, continuous representation space~\cite{zhai2022lit, chen2019uniter, lu2019vilbert}. This shared space supports transfer across a wide range of tasks, from zero-shot recognition~\cite{dosovitskiy2020image} and cross-modal retrieval~\cite{li2021align, lee2018stacked} to open-ended question answering~\cite{liu2023visual, goyal2017making}. The computational architecture that delivers this capability, however, differs fundamentally from that of biological perception. In a typical VLM pipeline, visual inputs are expanded into dense feature tokens while contextual language embeddings are produced by dense text encoders~\cite{radford2021learning, sun2023eva, tschannen2025siglip} or Large Language Model (LLM)-based decoders~\cite{liu2023visual, marafioti2025smolvlm}, so that inference is dominated by synchronous, high-throughput floating-point matrix multiplication and the associated memory movement~\cite{vasu2025fastvlm, du2023improving, pope2023efficiently}. Because computation proceeds statically, without an explicit dimension of time, the same cost is incurred for every input irrespective of how much of the scene is informative. The resulting energy and latency overheads are a principal obstacle to real-time edge intelligence, where rapid and energy-efficient perception of complex environments is a prerequisite for embodied systems and autonomous robotics.

Spiking Neural Networks (SNNs) offer a biologically grounded alternative that is well matched to the physical constraints of neuromorphic and edge platforms~\cite{chen2024artificial, li2025semantic}. By representing activations as discrete, sparse spikes distributed over time and integrating information through event-driven membrane dynamics, SNNs perform computation selectively, when temporally relevant events occur~\cite{han2020deep, patino2020event, stuijt2021mubrain}. Spiking Transformers~\cite{zhou2022spikformer, zhou2023spikingformer, yao2023spike, wang2023masked, lee2025spiking} have recently shown that the global context and long-range dependencies captured by self-attention are compatible with spike-based temporal processing, reaching competitive accuracy on demanding visual benchmarks. Progress has nonetheless remained concentrated on unimodal recognition. Extending spike-driven computation to higher-order cross-modal reasoning raises a distinct question: whether the continuous semantic embeddings of a modern VLM and the discrete temporal spike dynamics of a neuromorphic network can be reconciled without forfeiting the structure on which multimodal generalisation depends.

Two obstacles make this reconciliation difficult. \textbf{First}, temporal credit assignment and spike quantisation introduce optimisation constraints that distort fine-grained semantic geometry---precisely the high-dimensional structure that VLMs rely upon for cross-modal generalisation~\cite{neftci2019surrogate, yin2023accurate, xingting2025towards}. \textbf{Second}, spiking representations are sparse, temporal and dynamic, whereas conventional VLM embeddings are dense, static and without explicit temporal evolution. Matching features at a single layer or a single timestep is therefore insufficient, particularly for tasks that require grounding specific visual evidence in a linguistic query~\cite{auge2021survey, guo2021neural, chaudhry2025chronoplastic}. Direct conversion baselines make the consequence concrete: substituting discrete spikes for continuous activations degrades the semantic manifold rather than transporting it (Table~\ref{tab:module_abl}). This motivates a transfer framework that goes beyond changing the activation function.

Here we introduce SpikeVLM, an end-to-end spike-guided knowledge distillation framework that translates continuous multimodal representations into a compact, event-driven spiking architecture (Fig.~\ref{fig:teaser_spikformer}a). Rather than enforcing one-to-one feature regression between representations of fundamentally different type, SpikeVLM aligns the discrete temporal evolution of the spiking student with the continuous visual and linguistic manifolds of a frozen VLM teacher. Two components implement this idea. Token-level Consistent Hierarchical Knowledge Distillation (TCH-KD) enforces consistency across intermediate representations in both depth and time, using a structure-preserving relational loss to transfer token geometry and a membrane-potential regulariser to stabilise early-step spiking dynamics, so that the student accumulates multimodal semantics progressively as spikes integrate. Spike-based Multi-modality Alignment (SMMA) then applies a symmetric contrastive (InfoNCE) objective that anchors temporally aggregated spike-token summaries to the teacher's continuous image and text embeddings, restoring the cross-modal correspondence disrupted by conversion.

We evaluate SpikeVLM on three visual question-answering benchmarks spanning perception-centric and knowledge-intensive questions, with three teacher backbones of differing pre-training regime and scale, and on asynchronous event-camera streams. Under matched parameter and timestep budgets, SpikeVLM outperforms conversion-based and distillation-based spiking baselines throughout, improving on direct knowledge distillation by up to $+17.16\%$, and the margin is stable across teacher families, indicating that the framework is teacher-agnostic. With an OpenCLIP teacher, the spiking student retains $89.71\%$ of teacher accuracy while using $4.57\%$ of the parameters, $33.87\%$ fewer synaptic operations and $84.28\%$ less estimated energy; retention reaches $92.46\%$ across teacher backbones (Fig.~\ref{fig:teaser_spikformer}b). By harmonising continuous semantic manifolds with discrete temporal spike dynamics, this work establishes that cross-modal reasoning is attainable within an event-driven computational regime, and offers a viable path towards ultra-low-power vision-language intelligence for neuromorphic and embodied robotic systems.

%% file: sec/4_experiments_v2.tex
\section*{Results}
\label{sec:exp}

\subsection*{Spike-guided distillation improves accuracy across three VQA benchmarks}

\input{Tabs/comparison}

\noindent SpikeVLM improved visual question-answering accuracy over naive knowledge distillation (KD) in all nine combinations of teacher and benchmark (Table~\ref{tab:comparison}). We trained students using ALIGN~\cite{jia2021scaling}, OpenCLIP~\cite{cherti2023reproducible} and SigLIP2~\cite{tschannen2025siglip} as teachers and evaluated them on Visual7W, VQA-v2 and OK-VQA. During distillation, SpikeVLM matches token relationships across layers and simulation steps and aligns the student's spike representations with the teacher's image and text embeddings (Fig.~\ref{fig:kd_spikformer}). The mean gain over naive KD was $11.42$ percentage points, with each teacher--benchmark combination weighted equally. Gains ranged from $6.77$ points with ALIGN on OK-VQA to $17.16$ points with SigLIP2 on Visual7W.

The advantage also held against SNN--KD, the other distillation baseline for spiking students. Comparing the two methods within each teacher and benchmark gave a mean gain of $9.59$ percentage points for SpikeVLM. On Visual7W, SNN--KD itself improved on naive KD with all three teachers. Even against this stronger baseline, the gains for SpikeVLM ranged from $6.92$ points with ALIGN to $14.95$ with SigLIP2. On OK-VQA, OpenCLIP gave the largest improvement over SNN--KD ($12.27$ points). Thus the benefit of spike-guided distillation extended across both baselines, although the teacher yielding the largest margin depended on the task.

The student retained an average of $85.51\%$ of its teacher's accuracy across the nine comparisons. On VQA-v2, the gains over naive KD were similar across teachers, at $10.77$, $10.34$ and $10.73$ percentage points for ALIGN, OpenCLIP and SigLIP2, respectively. ALIGN gave the most accurate student on VQA-v2 ($61.92\%$), retaining $92.46\%$ of its teacher's $66.97\%$ accuracy. OpenCLIP gave the most accurate students on Visual7W ($65.91\%$) and OK-VQA ($51.73\%$). On OK-VQA, the ranking of the two leading teachers reversed after transfer. SigLIP2 scored $1.79$ percentage points above OpenCLIP before distillation, and the student trained with OpenCLIP scored $5.48$ points above the one trained with SigLIP2. Teacher accuracy alone would therefore have pointed to a different model for this benchmark.

Direct conversion provided a comparison with a spiking network that retained approximately the full teacher parameter count. On OK-VQA, converting OpenCLIP gave $43.09\%$ accuracy. The student distilled from the same teacher used $4.57\%$ of its parameters and scored $8.64$ percentage points above the converted model (Table~\ref{tab:comparison}). The other end of this comparison was SigLIP2 on Visual7W. There, direct conversion and distillation gave nearly identical accuracy ($59.11\%$ and $59.14\%$, respectively), while the distilled student used $6.44\%$ of the teacher's parameters. In this case, the distinction between the two routes to a spiking model lay chiefly in the size of the network that produced the answers.

\subsection*{Visual evidence in the student's answers}

\begin{figure*}[t!]
    \centering

    \begin{subfigure}{\textwidth}
        \centering
        \includegraphics[width=1.02\linewidth]
        {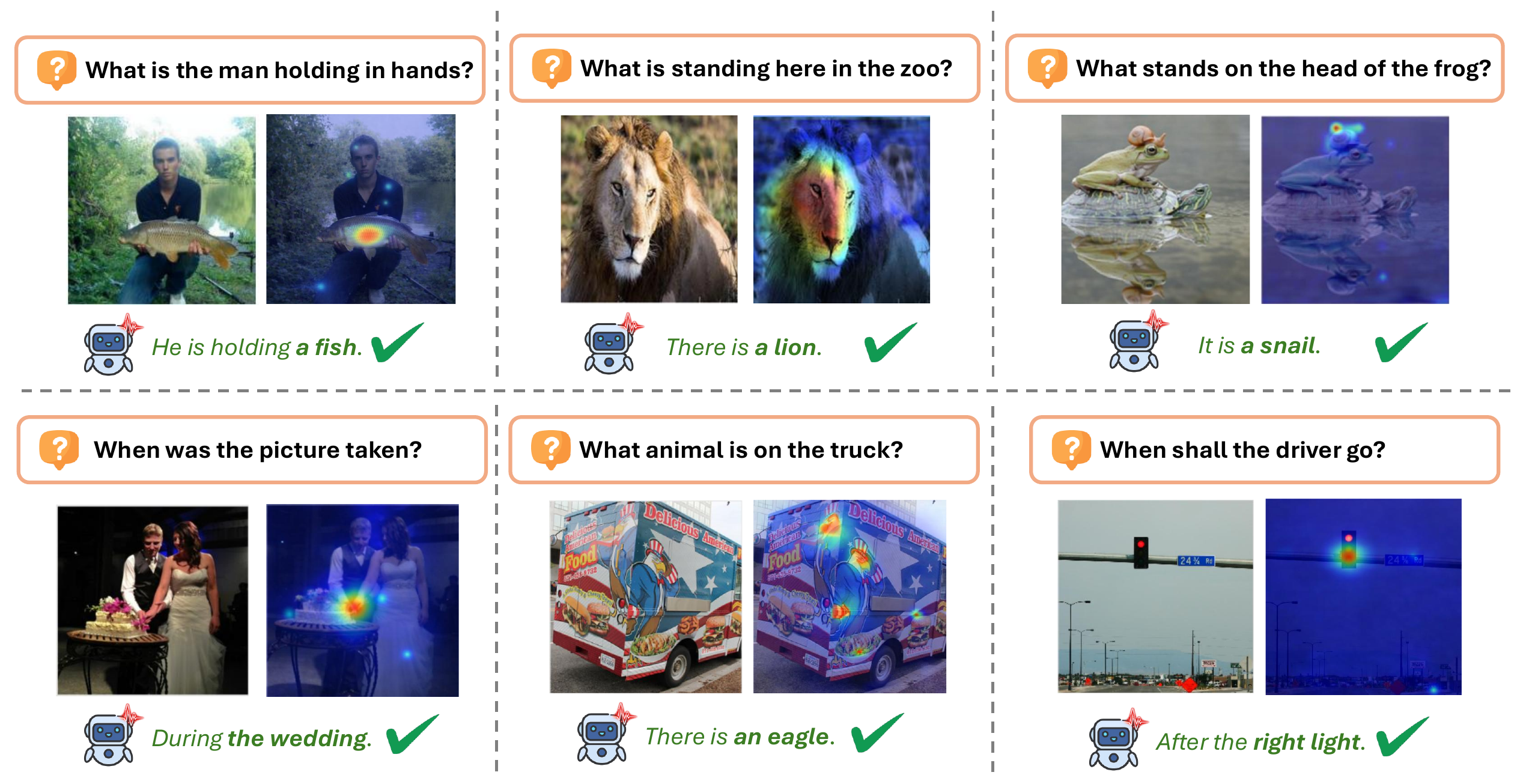}
        \caption{\textbf{Question-conditioned perception on static VQA.}
        Representative question--image pairs with attention heat maps
        showing where the spiking student focuses when producing the
        correct answer (green).}
        \label{fig:vis_results}
    \end{subfigure}

    \vspace{6pt}

    \begin{subfigure}{\textwidth}
        \centering
        \includegraphics[width=0.95\linewidth]
        {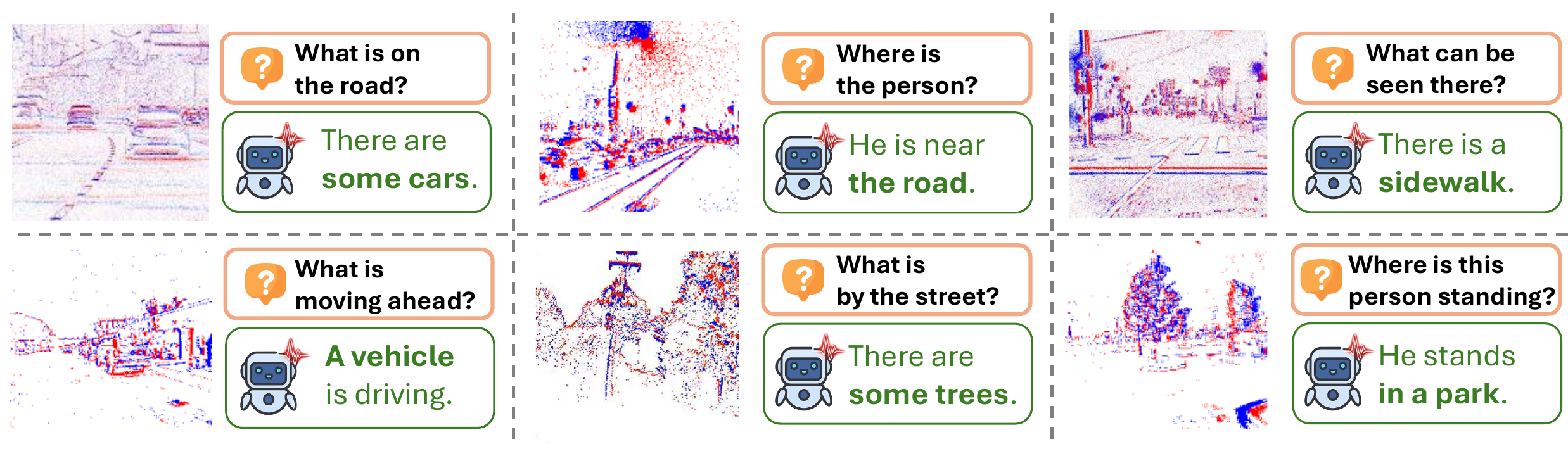}
        \caption{\textbf{Event-based VQA.}
        Qualitative examples of question-conditioned reasoning over
        asynchronous event streams.}
        \label{fig:results_nuero}
    \end{subfigure}

    \caption{\textbf{Qualitative visualization of SpikeVLM on static and
    event-based VQA.} (a) Question-conditioned perception on static images.
    (b) Question-conditioned reasoning over asynchronous event streams.}
    \label{fig:combined_visual_results}

    \vspace{-8pt}
\end{figure*}

Figure~\ref{fig:vis_results} pairs each question and answer with the student's attention map at the simulation step when it answered. Two questions ask about an object by specifying its location relative to a more prominent subject. When the question asks what the man is holding, attention is concentrated on the fish in his hands. When it asks what is on the frog's head, the highlighted region falls on the snail. A third question asks about the occasion on which a photograph was taken. The student answers that it was taken during a wedding, and the map highlights the area around the cake and the couple's hands. The maps highlight both individual objects and visual cues to the occasion.


\subsection*{Accuracy and inference cost of compact spiking students}

\input{Tabs/lightVLM}

On VQA-v2, the student distilled from OpenCLIP achieved $61.18\%$ accuracy in four simulation steps, retaining $89.71\%$ of the teacher's accuracy ($68.20\%$). The student had $19.52$\,M parameters compared with the teacher's $427$\,M, a reduction of $95.43\%$ (Table~\ref{tab:fast_vlm_comp}). Estimated energy per inference fell from $86.20$ to $13.55$\,mJ, a reduction of $84.28\%$ (Table~\ref{tab:efficiency}).

For the same teacher, the fraction of accuracy retained on VQA-v2 was also representative of the other static tasks (Table~\ref{tab:comparison}). The student's absolute accuracy differed by $14.18$ percentage points between Visual7W and OK-VQA. Expressed relative to OpenCLIP's score on each of these benchmarks, the corresponding values were $88.94\%$ and $89.41\%$. Across all three tasks the retention figures thus spanned less than one percentage point. In particular, the lower absolute score on OK-VQA accompanied a similar proportional reduction in accuracy after transfer.

The number of simulation steps was held at four in both spiking configurations in the energy comparison (Table~\ref{tab:efficiency}). For the CLIP-based pair, $Spiking$-8-768 gained $2.90$ percentage points over $Spik$-8-768 while estimated energy fell from $14.05$ to $13.55$\,mJ. The same ordering held for the ALIGN-based pair. Its more accurate configuration gained $1.47$ points and used an estimated $9.79$\,mJ, compared with $10.53$\,mJ for the other configuration. In both pairs, the higher accuracy was obtained within the same temporal budget and at a lower estimated cost per inference.

We also compared the OpenCLIP student with FastVLM~\cite{vasu2025fastvlm}, TinyCLIP and INT8-quantised OpenCLIP using matched VQA heads and consistent inference settings (Table~\ref{tab:fast_vlm_comp}). TinyCLIP, the smallest of these dense models at $84.6$\,M parameters, required an estimated $28.63$\,mJ per inference. SpikeVLM used $52.67\%$ less estimated energy. Its VQA-v2 accuracy was $0.99$ percentage points lower than TinyCLIP's ($61.18\%$ versus $62.17\%$), while its OK-VQA accuracy was $2.45$ points higher ($51.73\%$ versus $49.28\%$).

FastVLM was more accurate than SpikeVLM on both benchmarks, but the size of its lead differed by task. On OK-VQA, the two models were within $0.68$ percentage points of each other ($52.41\%$ for FastVLM and $51.73\%$ for SpikeVLM). On VQA-v2 the gap widened to $3.55$ points. FastVLM required an estimated $45.70$\,mJ per inference and had a latency of $5.48$\,ms. SpikeVLM used less estimated energy and had lower latency than FastVLM, with the closest accuracy match on OK-VQA.

Quantising OpenCLIP to INT8 kept all $427$\,M parameters and retained most of its full-precision VQA-v2 accuracy ($67.57\%$ versus $68.20\%$). This lowered estimated inference energy from $86.20$ to $60.35$\,mJ. In SpikeVLM, the teacher supplies supervision during training and only the student runs at inference. Among the models in Table~\ref{tab:fast_vlm_comp}, this student had the lowest estimated energy. SpikeVLM used less than half TinyCLIP's estimated energy per inference at a similar latency ($4.38$ versus $4.12$\,ms).

\subsection*{Visual question answering on event streams}

On EvQA~\cite{lou2025reconstruction}, the student received temporally binned camera events in place of static images, with the same text branch and answer head used in the static experiments. All three students used the same parameter budget and four simulation steps. SpikeVLM reached $56.95\%$ accuracy, exceeding the student without KD ($38.25\%$) by $18.70$ percentage points and the KD baseline ($43.47\%$) by $13.48$ points.

The event-based questions include both motion and spatial relationships (Fig.~\ref{fig:results_nuero}). Asked what is moving ahead, the student identifies a vehicle in motion. Other questions use the road as a reference. The student places a person near the road in one clip and identifies trees beside the street in another. As in the static examples in Fig.~\ref{fig:vis_results}, the question specifies which part of the scene to describe. Here the evidence comes from events accumulated over the clip.



\subsection*{Contribution of individual components}
\label{sec:abl}

\noindent \textit{\textbf{Module ablation.}} To isolate the contribution of each component, we selectively enabled the three modules---\textit{Conversion}, \textit{KD} and \textit{Alignment}---while holding the student backbone, training schedule and evaluation protocol fixed (Table~\ref{tab:module_abl}). Deltas quoted here are relative to the module-free spiking student, which reached $40.58\%$ accuracy (Table~\ref{tab:comparison}). Enabling any single module yielded limited improvement (mean accuracy $53.59\%$; $\Delta$ $+13.01\%$), indicating that no component alone bridges the representation gap between dense VLM embeddings and discrete spikes. Every pairwise combination improved on this (\textit{Conversion+KD}, $59.83\%$; \textit{Conversion+Alignment}, $62.12\%$; \textit{KD+Alignment}, $56.47\%$), which points to complementary roles for spike-friendly representation formation, knowledge transfer and cross-modal alignment. The full model, activating all three, reached $65.91\%$ ($\Delta$ $+25.33\%$)---a gain larger than the sum of the individual single-module gains, confirming that the three mechanisms interact rather than simply accumulate.

\input{Tabs/ablation}

\noindent \textit{\textbf{Loss ablation.}} We then enabled each distillation objective individually, with the conversion and alignment modules active, and compared against a \textit{w/o KD} baseline across CNN-based and transformer-based students of varying capacity (Table~\ref{tab:loss_abl}). Every single objective improved on \textit{w/o KD}, by $0.69$--$6.15$ percentage points depending on student architecture, so each provides a meaningful training signal for transferring multimodal knowledge. Their effects were distinguishable: $\mathcal{L}_{\mathrm{vkd}}$ contributed most to visual representation transfer, while $\mathcal{L}_{\mathrm{ling}}$ was complementary, better preserving linguistic semantics. Gains were consistent for both smaller and larger students, indicating that the loss design generalises across backbones and scales. Combining all objectives (full SpikeVLM) gave the highest accuracy, $65.91\%$, and the largest improvement over the corresponding \textit{w/o KD} student, confirming that the objectives are complementary than redundant.

%% file: Tabs/comparison.tex
\begin{table*}[t!]
\centering
\caption{\textbf{Quantitative comparison of SpikeVLM with alternative compression strategies on scene-level VQA benchmarks.}
$\Delta$ denotes the absolute accuracy improvement, in percentage points (pp), over the same student trained without knowledge distillation.
Accuracy retained and parameters retained are calculated relative to the corresponding full-precision teacher.
Boldface indicates the best student result within each teacher group.}
\label{tab:comparison}

\vspace{3pt}

\footnotesize
\renewcommand{\arraystretch}{1.16}
\setlength{\tabcolsep}{3pt}
\setlength{\fboxsep}{0pt}

\colorbox{naturebody}{%
\begin{tabularx}{\textwidth}{
    >{\centering\arraybackslash}p{1.25cm}
    >{\centering\arraybackslash}p{1.35cm}
    >{\centering\arraybackslash}p{1.00cm}
    >{\centering\arraybackslash}p{1.00cm}
    >{\raggedright\arraybackslash}X
    >{\centering\arraybackslash}p{1.00cm}
    >{\centering\arraybackslash}p{1.10cm}
    >{\centering\arraybackslash}p{1.50cm}
    >{\centering\arraybackslash}p{1.55cm}
}

\arrayrulecolor{black!50}
\hline
\rowcolor{naturehead}
\multicolumn{2}{c}{\textbf{Benchmark setting}} &
\multicolumn{2}{c}{\textbf{Full-precision teacher}} &
\multicolumn{5}{c}{\textbf{Compressed student}} \\
\arrayrulecolor{white}
\hline

\rowcolor{naturesubhead}
\textbf{Dataset} &
\makecell{\textbf{Teacher}\\\textbf{VLM}} &
\makecell{\textbf{Acc.}\\\textbf{(\%)}} &
\makecell{\textbf{Params}\\\textbf{(M)}} &
\textbf{Method} &
\makecell{\textbf{Acc.}\\\textbf{(\%) $\uparrow$}} &
\makecell{\textbf{$\Delta$}\\\textbf{(pp) $\uparrow$}} &
\makecell{\textbf{Acc.}\\\textbf{retained}\\\textbf{(\%) $\uparrow$}} &
\makecell{\textbf{Params}\\\textbf{retained}\\\textbf{(\%) $\downarrow$}} \\
\arrayrulecolor{black!50}
\hline

\multirow{15}{*}{\textbf{Visual7W}}
& \multirow{5}{*}{ALIGN}
& \multirow{5}{*}{72.86}
& \multirow{5}{*}{178}
& Student without KD
& 40.58 & -- & -- & -- \\
\arrayrulecolor{white}\cline{5-9}

& & & & Naive KD
& 50.61 & +10.03 & 69.46 & -- \\
\arrayrulecolor{white}\cline{5-9}

& & & & ANN--SNN conversion
& 57.84 & +17.26 & 79.39 & $\approx100$ \\
\arrayrulecolor{white}\cline{5-9}

& & & & SNN--KD
& 53.37 & +12.79 & 73.25 & -- \\
\arrayrulecolor{white}\cline{5-9}

& & & &
\cellcolor{naturebest}\textbf{SpikeVLM (ours)}
& \cellcolor{naturebest}\textbf{60.29}
& \cellcolor{naturebest}\textbf{+19.71}
& \cellcolor{naturebest}\textbf{82.75}
& \cellcolor{naturebest}\textbf{10.96} \\
\arrayrulecolor{black!30}\cline{2-9}

& \multirow{5}{*}{OpenCLIP}
& \multirow{5}{*}{74.11}
& \multirow{5}{*}{427}
& Student without KD
& 40.58 & -- & -- & -- \\
\arrayrulecolor{white}\cline{5-9}

& & & & Naive KD
& 48.94 & +8.36 & 66.04 & -- \\
\arrayrulecolor{white}\cline{5-9}

& & & & ANN--SNN conversion
& 58.37 & +17.79 & 78.76 & $\approx100$ \\
\arrayrulecolor{white}\cline{5-9}

& & & & SNN--KD
& 51.12 & +10.54 & 68.98 & -- \\
\arrayrulecolor{white}\cline{5-9}

& & & &
\cellcolor{naturebest}\textbf{SpikeVLM (ours)}
& \cellcolor{naturebest}\textbf{65.91}
& \cellcolor{naturebest}\textbf{+25.33}
& \cellcolor{naturebest}\textbf{88.94}
& \cellcolor{naturebest}\textbf{4.57} \\
\arrayrulecolor{black!30}\cline{2-9}

& \multirow{5}{*}{SigLIP2}
& \multirow{5}{*}{76.34}
& \multirow{5}{*}{303}
& Student without KD
& 40.58 & -- & -- & -- \\
\arrayrulecolor{white}\cline{5-9}

& & & & Naive KD
& 41.98 & +1.40 & 54.99 & -- \\
\arrayrulecolor{white}\cline{5-9}

& & & & ANN--SNN conversion
& 59.11 & +18.53 & 77.43 & $\approx100$ \\
\arrayrulecolor{white}\cline{5-9}

& & & & SNN--KD
& 44.19 & +3.61 & 57.89 & -- \\
\arrayrulecolor{white}\cline{5-9}

& & & &
\cellcolor{naturebest}\textbf{SpikeVLM (ours)}
& \cellcolor{naturebest}\textbf{59.14}
& \cellcolor{naturebest}\textbf{+18.56}
& \cellcolor{naturebest}\textbf{77.47}
& \cellcolor{naturebest}\textbf{6.44} \\
\arrayrulecolor{black!50}\hline

\multirow{15}{*}{\textbf{VQA v2.0}}
& \multirow{5}{*}{ALIGN}
& \multirow{5}{*}{66.97}
& \multirow{5}{*}{178}
& Student without KD
& 47.31 & -- & -- & -- \\
\arrayrulecolor{white}\cline{5-9}

& & & & Naive KD
& 51.15 & +3.84 & 76.38 & -- \\
\arrayrulecolor{white}\cline{5-9}

& & & & ANN--SNN conversion
& 57.91 & +10.60 & 86.47 & $\approx100$ \\
\arrayrulecolor{white}\cline{5-9}

& & & & SNN--KD
& 53.21 & +5.90 & 79.45 & -- \\
\arrayrulecolor{white}\cline{5-9}

& & & &
\cellcolor{naturebest}\textbf{SpikeVLM (ours)}
& \cellcolor{naturebest}\textbf{61.92}
& \cellcolor{naturebest}\textbf{+14.61}
& \cellcolor{naturebest}\textbf{92.46}
& \cellcolor{naturebest}\textbf{10.96} \\
\arrayrulecolor{black!30}\cline{2-9}

& \multirow{5}{*}{OpenCLIP}
& \multirow{5}{*}{68.20}
& \multirow{5}{*}{427}
& Student without KD
& 47.31 & -- & -- & -- \\
\arrayrulecolor{white}\cline{5-9}

& & & & Naive KD
& 50.84 & +3.53 & 74.54 & -- \\
\arrayrulecolor{white}\cline{5-9}

& & & & ANN--SNN conversion
& 58.28 & +10.97 & 85.45 & $\approx100$ \\
\arrayrulecolor{white}\cline{5-9}

& & & & SNN--KD
& 52.02 & +4.71 & 76.28 & -- \\
\arrayrulecolor{white}\cline{5-9}

& & & &
\cellcolor{naturebest}\textbf{SpikeVLM (ours)}
& \cellcolor{naturebest}\textbf{61.18}
& \cellcolor{naturebest}\textbf{+13.87}
& \cellcolor{naturebest}\textbf{89.71}
& \cellcolor{naturebest}\textbf{4.57} \\
\arrayrulecolor{black!30}\cline{2-9}

& \multirow{5}{*}{SigLIP2}
& \multirow{5}{*}{70.16}
& \multirow{5}{*}{303}
& Student without KD
& 47.31 & -- & -- & -- \\
\arrayrulecolor{white}\cline{5-9}

& & & & Naive KD
& 48.05 & +0.74 & 68.49 & -- \\
\arrayrulecolor{white}\cline{5-9}

& & & & ANN--SNN conversion
& 54.35 & +7.04 & 77.46 & $\approx100$ \\
\arrayrulecolor{white}\cline{5-9}

& & & & SNN--KD
& 50.44 & +3.13 & 71.89 & -- \\
\arrayrulecolor{white}\cline{5-9}

& & & &
\cellcolor{naturebest}\textbf{SpikeVLM (ours)}
& \cellcolor{naturebest}\textbf{58.78}
& \cellcolor{naturebest}\textbf{+11.47}
& \cellcolor{naturebest}\textbf{83.78}
& \cellcolor{naturebest}\textbf{6.44} \\
\arrayrulecolor{black!50}\hline

\multirow{15}{*}{\textbf{OK-VQA}}
& \multirow{5}{*}{ALIGN}
& \multirow{5}{*}{46.45}
& \multirow{5}{*}{178}
& Student without KD
& 31.27 & -- & -- & -- \\
\arrayrulecolor{white}\cline{5-9}

& & & & Naive KD
& 33.91 & +2.64 & 73.01 & -- \\
\arrayrulecolor{white}\cline{5-9}

& & & & ANN--SNN conversion
& 36.43 & +5.16 & 78.42 & $\approx100$ \\
\arrayrulecolor{white}\cline{5-9}

& & & & SNN--KD
& 35.12 & +3.85 & 75.62 & -- \\
\arrayrulecolor{white}\cline{5-9}

& & & &
\cellcolor{naturebest}\textbf{SpikeVLM (ours)}
& \cellcolor{naturebest}\textbf{40.68}
& \cellcolor{naturebest}\textbf{+9.41}
& \cellcolor{naturebest}\textbf{87.57}
& \cellcolor{naturebest}\textbf{10.96} \\
\arrayrulecolor{black!30}\cline{2-9}

& \multirow{5}{*}{OpenCLIP}
& \multirow{5}{*}{57.86}
& \multirow{5}{*}{427}
& Student without KD
& 31.27 & -- & -- & -- \\
\arrayrulecolor{white}\cline{5-9}

& & & & Naive KD
& 38.27 & +7.00 & 66.14 & -- \\
\arrayrulecolor{white}\cline{5-9}

& & & & ANN--SNN conversion
& 43.09 & +11.82 & 74.47 & $\approx100$ \\
\arrayrulecolor{white}\cline{5-9}

& & & & SNN--KD
& 39.46 & +8.19 & 68.20 & -- \\
\arrayrulecolor{white}\cline{5-9}

& & & &
\cellcolor{naturebest}\textbf{SpikeVLM (ours)}
& \cellcolor{naturebest}\textbf{51.73}
& \cellcolor{naturebest}\textbf{+20.46}
& \cellcolor{naturebest}\textbf{89.41}
& \cellcolor{naturebest}\textbf{4.57} \\
\arrayrulecolor{black!30}\cline{2-9}

& \multirow{5}{*}{SigLIP2}
& \multirow{5}{*}{59.65}
& \multirow{5}{*}{303}
& Student without KD
& 31.27 & -- & -- & -- \\
\arrayrulecolor{white}\cline{5-9}

& & & & Naive KD
& 39.34 & +8.07 & 65.94 & -- \\
\arrayrulecolor{white}\cline{5-9}

& & & & ANN--SNN conversion
& 42.07 & +10.80 & 70.53 & $\approx100$ \\
\arrayrulecolor{white}\cline{5-9}

& & & & SNN--KD
& 40.66 & +9.39 & 68.16 & -- \\
\arrayrulecolor{white}\cline{5-9}

& & & &
\cellcolor{naturebest}\textbf{SpikeVLM (ours)}
& \cellcolor{naturebest}\textbf{46.25}
& \cellcolor{naturebest}\textbf{+14.98}
& \cellcolor{naturebest}\textbf{77.54}
& \cellcolor{naturebest}\textbf{6.44} \\
\arrayrulecolor{black!50}
\hline

\end{tabularx}%
}

\arrayrulecolor{black}
\vspace{-4pt}
\end{table*}

%% file: Tabs/lightVLM.tex
\begin{table*}[t!]
\centering
\caption{\textbf{Accuracy and efficiency comparisons of SpikeVLM.}
\textbf{a}, Comparison with lightweight VLM variants on static VQA benchmarks.
\textbf{b}, Detailed energy analysis under ALIGN- and CLIP-based settings.
Compute is reported as FLOPs for ANN models and SOPS for spiking models.
All results are measured using matched VQA heads and consistent inference settings.}
\label{tab:combined_efficiency}

\vspace{3pt}
\footnotesize
\renewcommand{\arraystretch}{1.18}
\setlength{\tabcolsep}{0pt}
\setlength{\fboxsep}{0pt}

\colorbox{naturebody}{%
\begin{minipage}{\textwidth}
\vspace{4pt}

\begin{subtable}{\linewidth}
\centering
\captionsetup{
    justification=raggedright,
    singlelinecheck=false,
    margin=6pt,
    skip=4pt,
    labelfont=bf,
    textfont=bf
}
\caption{Comparison with lightweight VLM variants.}
\label{tab:fast_vlm_comp}

\begin{tabularx}{\linewidth}{
    @{}
    >{\hsize=1.35\hsize\linewidth=\hsize
      \raggedright\arraybackslash\hspace*{10pt}}X
    >{\hsize=1.85\hsize\linewidth=\hsize
      \raggedright\arraybackslash}X
    >{\hsize=.70\hsize\linewidth=\hsize
      \centering\arraybackslash}X
    >{\hsize=.95\hsize\linewidth=\hsize
      \centering\arraybackslash}X
    >{\hsize=.75\hsize\linewidth=\hsize
      \centering\arraybackslash}X
    >{\hsize=.75\hsize\linewidth=\hsize
      \centering\arraybackslash}X
    >{\hsize=.85\hsize\linewidth=\hsize
      \centering\arraybackslash}X
    >{\hsize=.80\hsize\linewidth=\hsize
      \centering\arraybackslash}X
    @{}
}

\arrayrulecolor{black!50}
\hline
\rowcolor{naturehead}
\multicolumn{2}{c}{\textbf{Model configuration}} &
\multicolumn{4}{c}{\textbf{Computational efficiency}} &
\multicolumn{2}{c}{\textbf{VQA performance}} \\
\arrayrulecolor{white}
\hline

\rowcolor{naturesubhead}
\textbf{Method} &
\textbf{Visual encoder} &
\makecell{\textbf{\#Params}\\\textbf{(M)}} &
\textbf{Compute} &
\makecell{\textbf{Latency}\\\textbf{(ms)}} &
\makecell{\textbf{Energy}\\\textbf{(mJ)}} &
\makecell{\textbf{VQA-v2}\\\textbf{Acc.}} &
\makecell{\textbf{OK-VQA}\\\textbf{Acc.}} \\
\arrayrulecolor{black!50}
\hline

\rowcolor{naturesubhead}
\multicolumn{8}{@{\hspace{10pt}}l}{\textit{Full teacher VLM}} \\

OpenCLIP &
ViT-L/14 &
427 &
18.75G FLOPs &
8.91 &
86.20 &
68.20 &
57.86 \\
\arrayrulecolor{black!25}
\hline

\rowcolor{naturesubhead}
\multicolumn{8}{@{\hspace{10pt}}l}{\textit{Lightweight VLMs (ANN)}} \\

FastVLM &
FastVLM vision encoder &
132.4 &
8.35G FLOPs &
5.48 &
45.70 &
64.73 &
52.41 \\
\arrayrulecolor{white}
\hline

TinyCLIP &
ViT-S/16 &
84.6 &
5.14G FLOPs &
4.12 &
28.63 &
62.17 &
49.28 \\
\arrayrulecolor{white}
\hline

Quantized VLM &
OpenCLIP (INT8) &
427 &
18.60G FLOPs &
7.63 &
60.35 &
67.57 &
56.93 \\
\arrayrulecolor{black!25}
\hline

\rowcolor{naturesubhead}
\multicolumn{8}{@{\hspace{10pt}}l}{\textit{Ours (spiking VLM)}} \\

\rowcolor{naturebest}
\textbf{SpikeVLM} &
\textbf{Spiking Transformer ($T{=}4$)} &
\textbf{19.52} &
\textbf{12.40G SOPS} &
\textbf{4.38} &
\textbf{13.55} &
\textbf{61.18} &
\textbf{51.73} \\
\arrayrulecolor{black!50}
\hline

\end{tabularx}
\end{subtable}

\vspace{9pt}

\begin{subtable}{\linewidth}
\centering
\captionsetup{
    justification=raggedright,
    singlelinecheck=false,
    margin=6pt,
    skip=4pt,
    labelfont=bf,
    textfont=bf
}
\caption{Detailed comparison of energy consumption.}
\label{tab:efficiency}

\begin{tabularx}{\linewidth}{
    @{}
    >{\hsize=1.10\hsize\linewidth=\hsize
      \raggedright\arraybackslash\hspace*{10pt}}X
    >{\hsize=.65\hsize\linewidth=\hsize
      \centering\arraybackslash}X
    >{\hsize=1.15\hsize\linewidth=\hsize
      \centering\arraybackslash}X
    >{\hsize=1.20\hsize\linewidth=\hsize
      \centering\arraybackslash}X
    >{\hsize=.90\hsize\linewidth=\hsize
      \centering\arraybackslash}X
    @{}
}

\arrayrulecolor{black!50}
\hline
\rowcolor{naturehead}
\textbf{Model} &
\textbf{Temporal setting} &
\multicolumn{2}{c}{\textbf{Computational efficiency}} &
\textbf{Performance} \\
\arrayrulecolor{white}
\hline

\rowcolor{naturesubhead}
\textbf{Method} &
\makecell{\textbf{Time}\\\textbf{steps}} &
\makecell{\textbf{Compute (G)}\\$\downarrow$} &
\makecell{\textbf{Energy (mJ)}\\$\downarrow$} &
\makecell{\textbf{VQA Acc.}\\$\uparrow$} \\
\arrayrulecolor{black!50}
\hline

\rowcolor{naturesubhead}
\multicolumn{5}{@{\hspace{10pt}}l}{\textit{ALIGN-based comparison}} \\

ALIGN &
1 &
7.82 FLOPs &
35.95 &
66.97 \\
\arrayrulecolor{white}
\hline

$Spik$-8-768 &
4 &
5.77 (26.21\%$\downarrow$) &
10.53 (70.71\%$\downarrow$) &
60.45 ($\sim$90.26\%) \\
\arrayrulecolor{white}
\hline

\rowcolor{naturebest}
\textbf{$Spiking$-8-768} &
\textbf{4} &
\textbf{5.64 (27.88\%$\downarrow$)} &
\textbf{9.79 (72.77\%$\downarrow$)} &
\textbf{61.92 ($\sim$92.46\%)} \\
\arrayrulecolor{black!25}
\hline

\rowcolor{naturesubhead}
\multicolumn{5}{@{\hspace{10pt}}l}{\textit{CLIP-based comparison}} \\

CLIP &
1 &
18.75 FLOPs &
86.20 &
68.20 \\
\arrayrulecolor{white}
\hline

$Spik$-8-768 &
4 &
12.68 (32.37\%$\downarrow$) &
14.05 (83.70\%$\downarrow$) &
58.78 ($\sim$86.19\%) \\
\arrayrulecolor{white}
\hline

\rowcolor{naturebest}
\textbf{$Spiking$-8-768} &
\textbf{4} &
\textbf{12.40 (33.87\%$\downarrow$)} &
\textbf{13.55 (84.28\%$\downarrow$)} &
\textbf{61.18 ($\sim$89.71\%)} \\
\arrayrulecolor{black!50}
\hline

\end{tabularx}
\end{subtable}

\vspace{4pt}
\end{minipage}%
}

\arrayrulecolor{black}
\vspace{-6pt}
\end{table*}

%% file: Tabs/ablation.tex
\newcommand{\cmark}{\ding{51}} \newcommand{\xmark}{\ding{55}}

\begin{table*}[t!]
\centering
\caption{\textbf{Ablation studies of SpikeVLM.}
\textbf{a}) Contributions of the three core modules.
\textbf{b}) Effects of different loss functions and student architectures.}
\label{tab:combined_ablation}

\vspace{3pt}
\footnotesize
\renewcommand{\arraystretch}{1.18}
\setlength{\tabcolsep}{0pt}
\setlength{\fboxsep}{0pt}

\colorbox{naturebody}{%
\begin{minipage}{\textwidth}
\vspace{4pt}

\begin{subtable}{\linewidth}
\centering
\captionsetup{
    justification=raggedright,
    singlelinecheck=false,
    margin=6pt,
    skip=4pt,
    labelfont=bf,
    textfont=bf
}
\caption{Ablation study of the three core modules in the VQA pipeline.}
\label{tab:module_abl}

\begin{tabularx}{\linewidth}{
    @{}
    >{\hsize=1.6\hsize\linewidth=\hsize
      \raggedright\arraybackslash\hspace*{10pt}}X
    >{\hsize=.9\hsize\linewidth=\hsize
      \centering\arraybackslash}X
    >{\hsize=.9\hsize\linewidth=\hsize
      \centering\arraybackslash}X
    >{\hsize=.9\hsize\linewidth=\hsize
      \centering\arraybackslash}X
    >{\hsize=.9\hsize\linewidth=\hsize
      \centering\arraybackslash}X
    >{\hsize=.9\hsize\linewidth=\hsize
      \centering\arraybackslash}X
    >{\hsize=.9\hsize\linewidth=\hsize
      \centering\arraybackslash}X
    @{}
}

\arrayrulecolor{black!50}
\hline
\rowcolor{naturehead}
\textbf{Ablation setting} &
\multicolumn{3}{c}{\textbf{Enabled modules}} &
\textbf{Model size} &
\multicolumn{2}{c}{\textbf{VQA performance}} \\
\arrayrulecolor{white}
\hline

\rowcolor{naturesubhead}[0pt][0pt]
\textbf{Setting} &
\textbf{Conversion} &
\textbf{KD} &
\textbf{Alignment} &
\makecell{\textbf{Params}\\\textbf{(M)}} &
\makecell{\textbf{Acc.}\\\textbf{(\%) $\uparrow$}} &
\makecell{\textbf{$\Delta$}\\\textbf{(pp) $\uparrow$}} \\
\arrayrulecolor{black!50}
\hline

w/o all
& \xmark & \xmark & \xmark
& 427 & 74.11 & -- \\
\arrayrulecolor{black!25}
\hline

Conversion only
& \cmark & \xmark & \xmark
& $\sim427$ & 58.37 & -15.74 \\
\arrayrulecolor{white}
\hline

KD only
& \xmark & \cmark & \xmark
& 19.52 & 48.94 & -25.17 \\
\arrayrulecolor{white}
\hline

Alignment only
& \xmark & \xmark & \cmark
& $\sim427$ & 53.45 & -20.66 \\
\arrayrulecolor{black!25}
\hline

Conversion + KD
& \cmark & \cmark & \xmark
& 19.52 & 59.83 & -14.28 \\
\arrayrulecolor{white}
\hline

Conversion + Alignment
& \cmark & \xmark & \cmark
& $\sim427$ & 62.12 & -11.99 \\
\arrayrulecolor{white}
\hline

KD + Alignment
& \xmark & \cmark & \cmark
& 19.52 & 56.47 & -17.64 \\
\arrayrulecolor{black!25}
\hline

\rowcolor{naturebest}
\textbf{SpikeVLM}
& \cmark & \cmark & \cmark
& \textbf{19.52}
& \textbf{65.91}
& \textbf{-8.20} \\
\arrayrulecolor{black!50}
\hline

\end{tabularx}
\end{subtable}

\vspace{8pt}

\begin{subtable}{\linewidth}
\centering
\captionsetup{
    justification=raggedright,
    singlelinecheck=false,
    margin=6pt,
    skip=4pt,
    labelfont=bf,
    textfont=bf
}
\caption{Ablation study of different loss functions and student architectures.}
\label{tab:loss_abl}

\begin{tabularx}{\linewidth}{
    @{}
    >{\centering\arraybackslash}p{1.60cm}
    >{\centering\arraybackslash}X
    >{\centering\arraybackslash}p{1.55cm}
    >{\centering\arraybackslash}p{2.25cm}
    >{\centering\arraybackslash}X
    >{\centering\arraybackslash}p{1.55cm}
    >{\centering\arraybackslash}p{2.25cm}
    @{}
}

\arrayrulecolor{black!50}
\hline
\rowcolor{naturehead}[0pt][0pt]
\textbf{Objective} &
\multicolumn{3}{c}{\textbf{CNN-based student}} &
\multicolumn{3}{c}{\textbf{Transformer-based student}} \\
\arrayrulecolor{white}
\hline

\rowcolor{naturesubhead}[0pt][0pt]
\textbf{Method} &
\makecell{\textbf{Student}\\\textbf{SNN}} &
\makecell{\textbf{Teacher}\\\textbf{Acc. (\%)}} &
\makecell{\textbf{SNN Acc. (\%)}\\\textbf{Gain (pp)}} &
\makecell{\textbf{Student}\\\textbf{SNN}} &
\makecell{\textbf{Teacher}\\\textbf{Acc. (\%)}} &
\makecell{\textbf{SNN Acc. (\%)}\\\textbf{Gain (pp)}} \\
\arrayrulecolor{black!50}
\hline

\multirow{3}{*}{w/o KD}
& $Res$-18 & -- & 52.47
& $Spik$-8-384 & -- & 61.35 \\
& $Res$-34 & -- & 54.13
& $Spik$-8-512 & -- & 62.12 \\
& $Res$-50 & -- & 55.88
& $Spik$-8-768 & -- & 63.64 \\
\arrayrulecolor{black!25}
\hline

\multirow{3}{*}{$+\mathcal{L}_{\mathrm{vkd}}$}
& $Res$-18
& \multirow{3}{*}{74.11}
& \textbf{58.62 (+6.15)}
& $Spik$-8-384
& \multirow{3}{*}{74.11}
& \textbf{62.41 (+1.06)} \\

& $Res$-34
&
& \textbf{59.21 (+5.08)}
& $Spik$-8-512
&
& \textbf{63.02 (+0.90)} \\

& $Res$-50
&
& \textbf{59.79 (+3.91)}
& $Spik$-8-768
&
& \textbf{64.58 (+0.94)} \\
\arrayrulecolor{black!25}
\hline

\multirow{3}{*}{$+\mathcal{L}_{\mathrm{ling}}$}
& $Res$-18
& \multirow{3}{*}{74.11}
& 58.07 (+5.60)
& $Spik$-8-384
& \multirow{3}{*}{74.11}
& 62.16 (+0.81) \\

& $Res$-34
&
& 58.88 (+4.75)
& $Spik$-8-512
&
& 62.87 (+0.75) \\

& $Res$-50
&
& 59.36 (+3.48)
& $Spik$-8-768
&
& 64.33 (+0.69) \\
\arrayrulecolor{black!50}
\hline

\end{tabularx}
\end{subtable}

\vspace{4pt}
\end{minipage}%
}

\arrayrulecolor{black}
\vspace{-6pt}
\end{table*}

%% file: sec/new_discussion.tex
\section*{Discussion}

Enabling multimodal intelligence on resource-constrained platforms requires more than compressing existing vision-language models. The dense and synchronous representations used by conventional VLMs are fundamentally different from the sparse, temporally evolving signals processed by spiking neural networks. SpikeVLM is proposed as a unified framework for translating multimodal knowledge between these two computational regimes. By preserving hierarchical semantic structure while aligning spike-based representations with the visual and linguistic spaces of a frozen teacher, SpikeVLM enables compact spiking networks to perform question-conditioned multimodal reasoning using event-driven computation.

\paragraph{Translating multimodal knowledge into spikes.}
Our findings suggest that transferring VLM knowledge to an SNN is not adequately addressed by direct feature regression or ANN-to-SNN conversion alone. These approaches largely treat spiking activations as approximations of continuous features and therefore overlook how information is accumulated over time. This limitation becomes particularly important for multimodal tasks, where the model must preserve not only visual content but also the semantic links between visual evidence and the question.

SpikeVLM addresses this challenge by treating temporal dynamics as an integral part of the transferred representation. TCH-KD constrains the student across network depth and simulation time, allowing multimodal semantics to emerge progressively as spikes accumulate. Its relational formulation preserves the organization of tokens rather than requiring a point-wise match between representations with fundamentally different activation characteristics. Membrane-potential guidance further stabilizes this process by linking emitted spikes to the underlying subthreshold dynamics from which they arise. SMMA then restores the correspondence between modalities by aligning temporally aggregated spike representations with both the visual and linguistic manifolds of the teacher. The two components therefore operate at complementary levels: TCH-KD preserves how semantic structure develops within the spiking network, whereas SMMA preserves how that structure relates across modalities.

The ablation studies support this interpretation by showing that conversion, distillation and cross-modal alignment cannot fully bridge the representation gap when applied independently. Their combination is necessary because successful spike-based multimodal learning depends simultaneously on an appropriate spiking initialization, temporally consistent knowledge transfer and preservation of the shared vision-language space. The effectiveness of the individual objectives across different student architectures further suggests that these principles are not restricted to a particular spiking backbone.

\paragraph{Grounded reasoning across sensory regimes.}
The qualitative analyses indicate that the learned spike representations retain question-conditioned visual information. Rather than responding solely through linguistic or answer-frequency priors, the student progressively concentrates on image regions relevant to the question being answered. This behaviour is consistent with the intended role of hierarchical token transfer and multi-scale alignment in preserving localized semantic evidence. These maps support visual grounding, although they cannot establish what caused an answer.

The extension from conventional images to asynchronous event streams is also important. Static images present visual information simultaneously, whereas event cameras encode changes sparsely over time. The ability to apply the same framework in both settings suggests that SpikeVLM learns a transferable relationship between temporal spike dynamics and multimodal semantic structure, rather than relying exclusively on a particular input encoding. This provides a natural connection between high-level vision-language understanding and event-driven sensing, which have largely developed as separate directions.

At the same time, compatibility with several teacher models should not be interpreted as complete independence from the teacher representation. Different VLMs organize their visual and linguistic spaces according to their architectures, pre-training data and learning objectives. The quality of spike-based transfer is therefore likely to depend on how well the teacher representation can be expressed through temporally sparse activity. Understanding this relationship may help identify teacher representations that are intrinsically more suitable for neuromorphic students.

\paragraph{Relevance to embodied and edge intelligence.}
SpikeVLM is particularly relevant to embodied systems that must maintain continuous multimodal perception under restricted energy, memory and thermal budgets. Examples include mobile robots, micro-aerial vehicles and intelligent sensors that must interpret visual observations in relation to instructions or contextual queries. In these settings, a dense VLM may be suitable as an offline teacher but impractical as an always-active inference model. SpikeVLM separates these roles: the large teacher provides multimodal supervision during training, and only the compact student runs at deployment.

This separation allows semantic knowledge acquired from large-scale vision-language pre-training to be reused without carrying the teacher's inference-time burden. More broadly, the framework provides a pathway for moving SNNs beyond conventional recognition towards context-dependent perception, in which the relevance of sensory evidence is determined by language or task context. Such capability is necessary for neuromorphic systems to participate in higher-level perception-reasoning-action loops rather than serving only as low-level event processors.

\paragraph{Limitations.}
Several limitations remain. First, the present study uses visual question answering as the primary setting for evaluating multimodal reasoning. Although this task requires visual grounding and linguistic conditioning, it does not capture the full range of capabilities associated with contemporary VLMs, including open-ended generation, multi-turn interaction, compositional planning and long-horizon reasoning. The current conclusions should therefore be restricted to the transfer of multimodal representations and question-conditioned inference rather than interpreted as evidence that spiking models already reproduce the complete reasoning capacity of large generative VLMs.

Second, the event-based evaluation covers only an initial set of asynchronous visual conditions. Broader validation is needed under variations in illumination, motion, sensor noise and temporal sparsity, as well as in scenarios where static and event-based observations must be combined. SpikeVLM also inherits the limitations of knowledge distillation: biases, missing knowledge and erroneous associations in the teacher may be transferred to the student. Human-facing deployment calls for evaluation of robustness, calibration and bias.

Finally, the current efficiency analysis is based on computational and energy models rather than end-to-end measurements on a physical neuromorphic platform. Actual deployment efficiency will depend on memory access, spike scheduling, sensor preprocessing, communication overhead and hardware utilization. For frame-based inputs, the cost of converting dense images into spike sequences must also be considered. Hardware measurements are therefore required to determine how the observed sparsity translates into system-level improvements.

\paragraph{Looking forward.}
Future work will focus on implementing SpikeVLM on neuromorphic and edge platforms and evaluating it within closed-loop robotic systems. Adaptive temporal computation could allow the student to allocate fewer simulation steps to simple inputs while accumulating additional evidence for ambiguous questions. Activity-aware routing and hardware-algorithm co-design may further translate representational sparsity into practical reductions in latency and energy consumption.

Extending the framework to generative language decoding and instruction-conditioned action modelling would enable more complete embodied interaction. Incorporating event vision together with audio, tactile and proprioceptive signals could also establish a shared spike-based representation for multisensory reasoning. These directions would test whether the principles introduced here can scale from visual question answering to long-horizon perception, reasoning and action in dynamic environments.

Taken together, SpikeVLM demonstrates that the shared semantic structure of vision and language can be expressed through temporally evolving spike representations. By connecting large-scale multimodal knowledge with sparse event-driven computation, the framework could support efficient, always-on embodied perception.

\begin{figure*}[t!]
    \centering
    \includegraphics[width=0.95\linewidth]{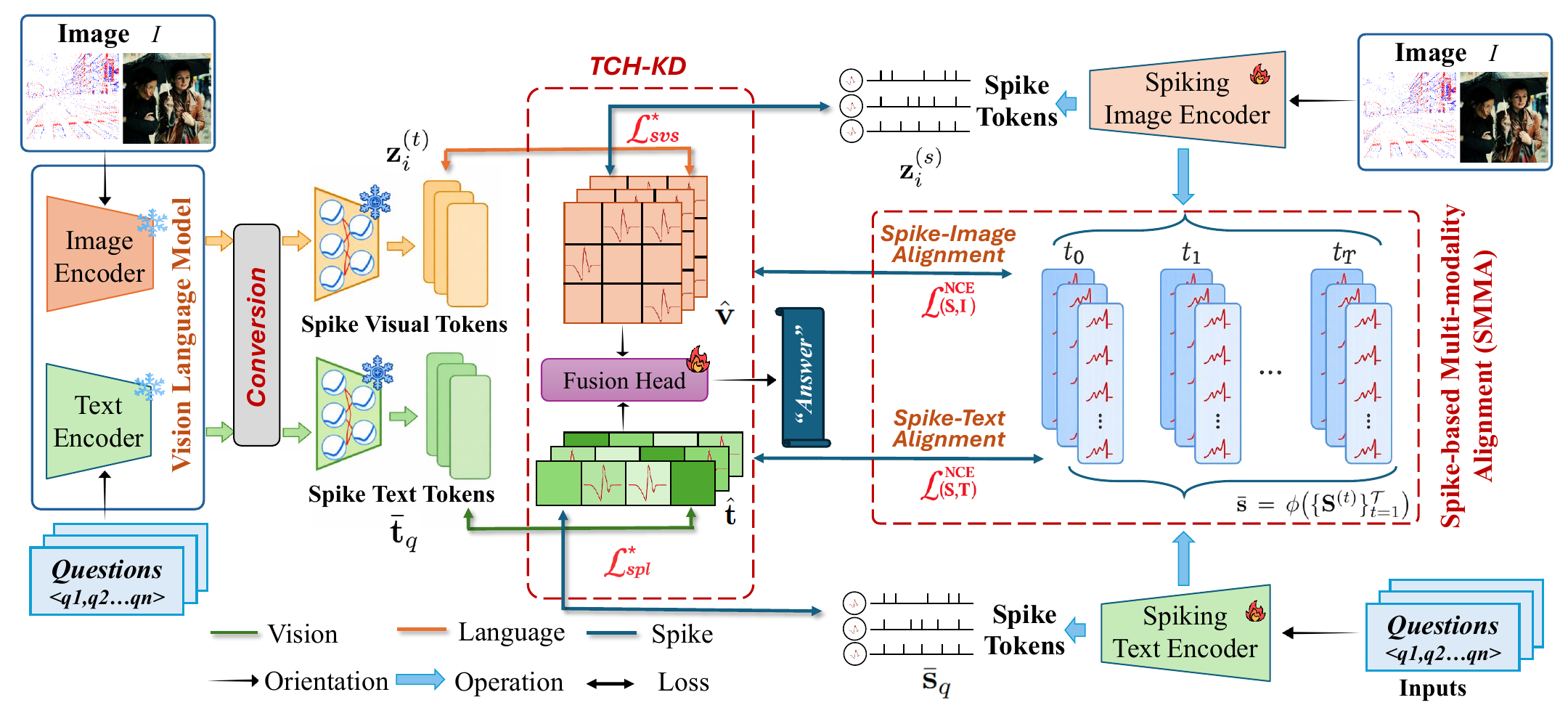}
    \vspace{-10pt}
    \caption{\textbf{An overview of our proposed SpikeVLM framework that consists of two key objectives.} (i) Token-level Consistent Hierarchical Knowledge Distillation (TCH-KD) to match intermediate representations across layers and time, and (ii) Spike-based Multi-modality Alignment (SMMA) to align spike visual or text tokens with the multimodal space for accurate, energy-efficient SpikeVLM-based VQA.}
    \label{fig:kd_spikformer}
    \vspace{-10pt}
\end{figure*}

%% file: sec/3_method_v2.tex
\section*{Method}

\subsection*{Overview}

An overview of the proposed framework is given in Fig.~\ref{fig:kd_spikformer}. The central idea is to \textit{align the discrete temporal dynamics of a spiking student with the continuous visual and linguistic manifolds of a vision--language model (VLM) teacher through a unified multi-scale distillation framework}, rather than to regress student features onto teacher features point by point. A pretrained VLM is kept frozen and its image and text encoders are exposed to paired image--text inputs. In parallel, a spiking transformer student processes either neuromorphic event streams or conventional images after a suitable encoding, producing temporally evolving \textit{spike tokens}. A lightweight conversion module maps the frozen teacher into a spiking counterpart whose activations are directly comparable to the student's spike tokens, which makes supervision available at every simulation step rather than only at the output. Two modules then operate in series: Token-level Consistent Hierarchical Knowledge Distillation (TCH-KD), which matches intermediate representations across network depth and simulation time, and Spike-based Multi-modality Alignment (SMMA), which restores the cross-modal correspondence that conversion alone disrupts.

\noindent\textbf{Notation.} Throughout, $\tau \in \{1,\dots,T\}$ indexes the simulation timestep and $T$ denotes the total number of steps. Superscripts $(t)$ and $(s)$ denote teacher-derived and student quantities, respectively; time is always written as an argument, so that $\mathbf{z}^{(s)}_i(\tau)$ is the student's $i$-th token at step $\tau$. We reserve $\rho$ for the softmax temperature used in answer distillation and $\theta$ for the InfoNCE temperature, and denote a question by $Q$. $\mathrm{Norm}(\cdot)$ denotes $\ell_2$ normalisation.

\subsection*{Spiking neurons and ANN--SNN conversion}
\label{sec:cov}

The student and the converted teacher both use leaky integrate-and-fire neurons with a soft reset. For layer $\ell$ at step $\tau$, the membrane potential $\mathbf{m}^{\ell}$, spike output $\mathbf{s}^{\ell}$ and post-reset potential $\mathbf{v}^{\ell}$ evolve as
\begin{align}
\mathbf{m}^{\ell}(\tau) &= \mathbf{v}^{\ell}(\tau-1) + \mathbf{W}^{\ell}\mathbf{x}^{\ell-1}(\tau), \label{eq:lif_charge}\\
\mathbf{s}^{\ell}(\tau) &= H\!\left(\mathbf{m}^{\ell}(\tau) - \vartheta^{\ell}\right), \label{eq:lif_fire}\\
\mathbf{v}^{\ell}(\tau) &= \mathbf{m}^{\ell}(\tau) - \vartheta^{\ell}\,\mathbf{s}^{\ell}(\tau), \label{eq:lif_reset}
\end{align}
where $\vartheta^{\ell}$ is the firing threshold and $H(\cdot)$ the Heaviside step function, whose gradient is replaced by a surrogate during training. The quantity that carries information between layers is the average postsynaptic potential over the simulation window,
\begin{equation}
\bar{\mathbf{x}}^{\ell}(T) = \frac{\vartheta^{\ell}}{T}\sum_{\tau=1}^{T}\mathbf{s}^{\ell}(\tau),
\label{eq:avg_pp}
\end{equation}
and ANN--SNN conversion proceeds by establishing an explicit correspondence between the activation of an analogue neuron and this time-averaged response, following the formulation of Bu et al.~\cite{bu2023optimal}. Summing equations~(\ref{eq:lif_charge})--(\ref{eq:lif_reset}) over the window shows that the discrepancy between the two is governed by the residual term $\left(\mathbf{v}^{\ell}(T)-\mathbf{v}^{\ell}(0)\right)/T$, which vanishes as $T$ grows; this is why conversion supplies a temporally compatible teacher signal at moderate $T$ but, on its own, is not sufficient to preserve semantic structure (Table~\ref{tab:module_abl}). See the Supplementary Information for the derivation.

\subsection*{Token-level consistent hierarchical distillation}
\label{sec:kd}

Distilling a VLM into a spiking student is most effective when supervision respects two properties simultaneously: the hierarchical organisation of transformer representations, and the fact that a spiking network accumulates evidence over time rather than computing it in one pass. Aligning only final features honours neither. TCH-KD therefore matches intermediate tokens across both layers and timesteps, so that the student is guided towards teacher-like structure at every stage of the temporal integration.

\noindent\textbf{Spiking visual distillation.} Let $\mathbf{E}^{\text{V}}_{\text{ann}}$ denote the frozen VLM visual encoder and $\mathbf{E}^{\text{V}}_{\text{snn}}=\mathrm{Convert}(\mathbf{E}^{\text{V}}_{\text{ann}})$ its converted spiking counterpart. Given an input image $I$, the converted encoder produces spike-token sequences $\{\mathbf{z}^{(t)}_i(\tau)\}_{i=1}^{N}$ over $\tau=1,\dots,T$, and the spiking student outputs $\{\mathbf{z}^{(s)}_i(\tau)\}_{i=1}^{N}$. We combine a \textit{structure-preserving} relational loss, which transfers spatial token geometry, with a \textit{temporal regulariser}, which stabilises the discrete dynamics:
\begin{equation}
\label{eq:l_vis_total_conv}
\mathcal{L}_{\mathrm{vkd}}
= \lambda_{\mathrm{rel}}\,\mathcal{L}_{\mathrm{rel}}
+ \lambda_{\mathrm{dyn}}\,\mathcal{L}_{\mathrm{dyn}},
\end{equation}
where $\lambda_{\mathrm{rel}}$ and $\lambda_{\mathrm{dyn}}$ balance structural supervision against temporal stability and may be scheduled during training.

\noindent\textit{Structure-preserving relational loss.} Layout and object-boundary information is encoded not in individual token values but in the relations between tokens, which are far more robust to the quantisation introduced by spiking. We therefore match pairwise token relations rather than the tokens themselves. At each step $\tau$, spike tokens are projected through lightweight adapters $W_t$ and $W_s$ and normalised,
\begin{equation}
\label{eq:proj_tokens}
\tilde{\mathbf{f}}^{(t)}_i(\tau)=\mathrm{Norm}\!\big(W_t\,\mathbf{z}^{(t)}_i(\tau)\big),\quad
\tilde{\mathbf{f}}^{(s)}_i(\tau)=\mathrm{Norm}\!\big(W_s\,\mathbf{z}^{(s)}_i(\tau)\big),
\end{equation}
from which we form cosine-distance matrices $D^{(t)}(\tau),D^{(s)}(\tau)\in\mathbb{R}^{N\times N}$ with $D^{(\cdot)}_{ij}(\tau)=1-\langle \tilde{\mathbf{f}}^{(\cdot)}_i(\tau),\tilde{\mathbf{f}}^{(\cdot)}_j(\tau)\rangle$ and minimise their deviation, averaged over time:
\begin{equation}
\label{eq:l_rel_conv}
\mathcal{L}_{\mathrm{rel}}
=
\frac{1}{T}\sum_{\tau=1}^{T}
\frac{1}{N^{2}}\sum_{i=1}^{N}\sum_{j=1}^{N}
\mathrm{Huber}_{\delta}\!\left(D^{(s)}_{ij}(\tau)-D^{(t)}_{ij}(\tau)\right).
\end{equation}
Here $\mathrm{Huber}_{\delta}(e)=\tfrac{1}{2}e^{2}$ for $|e|\le\delta$ and $\delta(|e|-\tfrac{1}{2}\delta)$ otherwise, with $\delta$ set as reported in the Supplementary Information. The Huber form matters: discrete spikes generate occasional large relational outliers, and a squared penalty would let these dominate the gradient. The objective thus encourages the student to internalise teacher-like token geometry, both local neighbourhood and global layout, instead of regressing towards per-token averages.

\noindent\textit{Temporal dynamics regularisation.} Although the converted teacher provides temporally compatible supervision, optimising a spiking transformer remains unstable because spikes are sparse and early steps are dominated by noise. We regularise the student's temporal evolution using membrane-potential-guided consistency. Let $\mathbf{m}_i(\tau)$ denote the student's membrane-potential feature for token $i$ at step $\tau$ and $\mathbf{p}_{\tau}$ a learnable phase encoding of the same dimension, which allows the target to differ systematically across steps rather than forcing every step towards a single state. We penalise disagreement between normalised spike tokens and their membrane trajectory:
\begin{equation}
\footnotesize
\label{eq:l_dyn_conv}
\mathcal{L}_{\mathrm{dyn}}
=
\frac{1}{NT}\sum_{i=1}^{N}\sum_{\tau=1}^{T}
\left\|
\mathrm{Norm}\!\big(W_s\,\mathbf{z}^{(s)}_i(\tau)\big)
-
\mathrm{Norm}\!\big(\mathbf{m}_i(\tau)+\mathbf{p}_{\tau}\big)
\right\|_2^{2}.
\end{equation}
This term links spikes to their underlying subthreshold state, yielding smooth, VLM-compatible representations over time.

\noindent\textbf{Spiking linguistic distillation.} Supervision on the language side is defined at the question level and optimised for answer prediction, rather than for category assignment as in recognition. Let $\mathbf{E}^{\text{T}}_{\text{ann}}$ be the frozen VLM text encoder and $\mathbf{E}^{\text{T}}_{\text{snn}}=\mathrm{Convert}(\mathbf{E}^{\text{T}}_{\text{ann}})$ its converted counterpart. Given a question $Q$, the converted teacher emits spiking token features $\{\mathbf{h}^{(t)}_j(\tau)\}_{j=1}^{N_q}$, which we aggregate over time by token pooling $\mathrm{Pool}(\cdot)$:
\begin{equation}
\bar{\mathbf{t}}_{q}
=
\frac{1}{T}\sum_{\tau=1}^{T}\mathrm{Pool}\!\left(\{\mathbf{h}^{(t)}_j(\tau)\}_{j=1}^{N_q}\right),
\qquad
\tilde{\mathbf{t}}_{q}=c_{\text{txt}}\!\left(\bar{\mathbf{t}}_{q}\right),
\label{eq:teacher_q_embed}
\end{equation}
with $c_{\text{txt}}(\cdot)$ a lightweight projector to the student dimension. The student's text encoder produces $\{\mathbf{h}^{(s)}_j(\tau)\}_{j=1}^{N_q}$, aggregated identically:
\begin{equation}
\bar{\mathbf{s}}_{q}
=
\frac{1}{T}\sum_{\tau=1}^{T}\mathrm{Pool}\!\left(\{\mathbf{h}^{(s)}_j(\tau)\}_{j=1}^{N_q}\right),
\qquad
\tilde{\mathbf{s}}_{q}=\mathrm{Norm}\!\left(W_q\,\bar{\mathbf{s}}_{q}\right),
\label{eq:student_q_embed}
\end{equation}
where $W_q$ is a lightweight adapter. Question-level representations are aligned in the shared space by
\begin{equation}
\mathcal{L}_{q}
=
\left\|
\mathrm{Norm}\!\left(\tilde{\mathbf{t}}_{q}\right)
-
\tilde{\mathbf{s}}_{q}
\right\|_{2}^{2}.
\label{eq:l_q}
\end{equation}

Representation alignment alone does not guarantee that the student reproduces the teacher's decisions, so we additionally distil the answer distribution. With $\mathbf{a}_{t},\mathbf{a}_{s}\in\mathbb{R}^{|\mathcal{V}_a|}$ the teacher and student logits over an answer vocabulary $\mathcal{V}_a$ (the standard VQA answer set or a decoder vocabulary), we minimise a temperature-scaled Kullback--Leibler divergence with temperature $\rho$:
\begin{equation}
\mathcal{L}_{a}
=
\rho^{2}\,\mathrm{KL}\!\left(
\mathrm{softmax}\!\left(\frac{\mathbf{a}_{t}}{\rho}\right)
\,\Big\|\,
\mathrm{softmax}\!\left(\frac{\mathbf{a}_{s}}{\rho}\right)
\right).
\label{eq:l_a}
\end{equation}
The $\rho^{2}$ factor keeps gradient magnitudes comparable across temperatures. The linguistic objective is
\begin{equation}
\label{eq:l_lingual_total_vqa}
\mathcal{L}_{\mathrm{ling}}
=
\lambda_{q}\,\mathcal{L}_{q}
+
\lambda_{a}\,\mathcal{L}_{a},
\end{equation}
balancing representation alignment against answer-level supervision. Gradients propagate only through the student and the lightweight adapters; both converted teacher encoders remain frozen.

\subsection*{Spike-based multi-modality alignment}
\label{sec:alignment}

Distillation transfers structure within each modality, but two mismatches remain between dense teacher embeddings and event-driven student dynamics: one of modality and one of time. Conversion compounds the problem, because applying it to a VLM can disrupt the teacher's original vision--language correspondence---the mechanism visible in our module ablation. Rather than forcing a one-to-one feature regression under this mismatch, SMMA supplies supervision at several levels of abstraction and across timesteps, aligning summarised spike-token representations to prototypes in both modalities through \textit{spike--image} and \textit{spike--text} alignment. Each is implemented as a symmetric InfoNCE objective that exploits in-batch negatives, which yields a relative rather than absolute alignment signal and is therefore tolerant of the residual scale mismatch between the two representations.

\noindent\textbf{Teacher and student representations.} For a paired sample $(I,Q)$, the frozen teacher produces image and text embeddings $\mathbf{v}=f_I(I)\in\mathbb{R}^{d}$ and $\mathbf{t}=f_L(Q)\in\mathbb{R}^{d}$, optionally with intermediate token features from several layers. The spiking student outputs spike-token states $\mathbf{S}(\tau)\in\mathbb{R}^{n\times d_s}$ over $\tau=1,\dots,T$, where $n$ is the number of tokens and $d_s$ the student hidden dimension. A readout $\phi(\cdot)$---firing rate, membrane potential or time-averaged features---summarises the temporal sequence into $\bar{\mathbf{s}}=\phi\!\left(\{\mathbf{S}(\tau)\}_{\tau=1}^{T}\right)$. Lightweight projection heads then map student and teacher features into a shared $d$-dimensional space, $\hat{\mathbf{s}}=g_s(\bar{\mathbf{s}})$, $\hat{\mathbf{v}}=g_v(\mathbf{v})$ and $\hat{\mathbf{t}}=g_t(\mathbf{t})$, each followed by $\ell_2$ normalisation.

\noindent\textbf{Symmetric InfoNCE.} For a minibatch of size $B$, let $\hat{\mathbf{x}}_i$ and $\hat{\mathbf{y}}_i$ be matched pairs, with all non-matching pairs serving as negatives. With cosine similarity $\mathrm{sim}(\mathbf{a},\mathbf{b})=\mathbf{a}^{\top}\mathbf{b}$ and temperature $\theta>0$,
\begin{equation}
\mathcal{L}_{x\rightarrow y}
=
-\frac{1}{B}\sum_{i=1}^{B}
\log
\frac{
\exp\!\big(\mathrm{sim}(\hat{\mathbf{x}}_i,\hat{\mathbf{y}}_i)/\theta\big)
}{
\sum_{j=1}^{B}
\exp\!\big(\mathrm{sim}(\hat{\mathbf{x}}_i,\hat{\mathbf{y}}_j)/\theta\big)
},
\label{eq:infonce_dir}
\end{equation}
and the symmetric objective averages both directions,
\begin{equation}
\mathcal{L}_{\mathrm{NCE}}(\hat{\mathbf{x}},\hat{\mathbf{y}})
=
\tfrac{1}{2}\big(\mathcal{L}_{x\rightarrow y} + \mathcal{L}_{y\rightarrow x}\big),
\label{eq:infonce_sym}
\end{equation}
with $\mathcal{L}_{y\rightarrow x}$ defined by exchanging $\hat{\mathbf{x}}$ and $\hat{\mathbf{y}}$. Symmetry prevents the student from collapsing onto a subspace of the teacher embedding that happens to be easy to retrieve in one direction only. Applying this to the student spike summary against each teacher modality gives
\begin{equation}
\mathcal{L}_{S,I} = \mathcal{L}_{\mathrm{NCE}}(\hat{\mathbf{s}}, \hat{\mathbf{v}}),
\qquad
\mathcal{L}_{S,T} = \mathcal{L}_{\mathrm{NCE}}(\hat{\mathbf{s}}, \hat{\mathbf{t}}).
\label{eq:spike_image}
\end{equation}

\noindent\textbf{Multi-scale token alignment.} Sequence-level summaries capture global correspondence but discard the token-level detail that question-conditioned perception requires. We therefore also align intermediate features from a set of layers $\mathcal{M}$. Let $\mathbf{S}_{\ell}(\tau)$ be student spike tokens at layer $\ell$ and step $\tau$, and $\mathbf{U}_{\ell}$ the corresponding teacher token features (image, text or fused tokens). After temporal aggregation and projection into $\hat{\mathbf{s}}_{\ell}$ and $\hat{\mathbf{u}}_{\ell}$,
\begin{equation}
\mathcal{L}_{\mathrm{MS}}
=
\sum_{\ell \in \mathcal{M}} w_{\ell}\,
\mathcal{L}_{\mathrm{NCE}}(\hat{\mathbf{s}}_{\ell}, \hat{\mathbf{u}}_{\ell}),
\label{eq:multiscale}
\end{equation}
where $w_{\ell}$ weights each scale.

\subsection*{Overall training objective}

The student is optimised end-to-end with a single objective combining task supervision, hierarchical distillation and cross-modal alignment: $\mathcal{L}
=
\mathcal{L}_{\mathrm{task}}
+ \lambda_{\mathrm{vkd}}\,\mathcal{L}_{\mathrm{vkd}}
+ \lambda_{\mathrm{ling}}\,\mathcal{L}_{\mathrm{ling}}
+ \lambda_{S,I}\,\mathcal{L}_{S,I}
+ \lambda_{S,T}\,\mathcal{L}_{S,T}
+ \lambda_{\mathrm{MS}}\,\mathcal{L}_{\mathrm{MS}},$
where $\mathcal{L}_{\mathrm{task}}$ is the answer-prediction loss on ground-truth annotations and the weights are constrained to $\sum_i \lambda_i = 1$. Because sparse early-step spiking makes the relational term noisy at initialisation, $\lambda_{\mathrm{rel}}$ is warmed in from a small value while the remaining weights are rescaled to preserve this constraint; full settings are reported in the Supplementary Information. Only the student and the lightweight adapters and projection heads receive gradients: the VLM teacher and both of its converted spiking encoders remain frozen throughout. Only the spiking student runs at inference.